# ARM-FAT: Adaptive veRtex Mixup Federated Adversarial Training Against Adversarial Attacks

Eyüpcan Çelik[*], Mehmet Kemal Güllü

*Department of Electrical and Electronics Engineering, İzmir Bakırçay University, İzmir, Türkiye*

eyupcancelik20@gmail.com, kemal.gullu@bakircay.edu.tr

*Corresponding author

## Abstract

The growing concerns regarding data privacy have propelled Federated Learning (FL) as a leading distributed machine learning paradigm, eliminating the need for centralized data pools. However, the distributed and heterogeneous nature of FL systems introduces critical security vulnerabilities, particularly rendering them highly susceptible to adversarial attacks. To address these threats, this study proposes a novel defense mechanism named Adaptive veRtex Mixup Federated Adversarial Training (ARM-FAT). Building upon the AVmixup algorithm, the proposed ARM-FAT method integrates a clean data representation loss and a robustness representation loss with an AVmixup loss term that is dynamically scaled by an adaptive coefficient based on cosine similarity. To validate its efficacy, ARM-FAT is extensively evaluated against state-of-the-art adversarial training methods across multiple datasets (MNIST, Fashion-MNIST, CIFAR-10, CIFAR-100), various deep learning architectures, diverse aggregation algorithms (FedAvg, FedProx), and varying client densities under both IID and non-IID settings. The experimental results demonstrate that ARM-FAT systematically outperforms or remains highly competitive with existing defense baselines against a wide spectrum of adversarial attacks. Ultimately, ARM-FAT presents a highly scalable and robust defense framework, ensuring the reliability of FL systems in real-world scenarios. The official implementation of ARM-FAT is available at *https://github.com/Skyress1/ARM-FAT*.

# 1. Introduction

In recent years, the rapid advances in the field of artificial intelligence have opened new horizons in data processing and analysis. Two of the most notable approaches in this field are machine learning and deep learning. While machine learning allows computers to make predictions for new situations by learning from past data, deep learning is an effective model for understanding more complex structures inspired by the neural networks of the human brain. The success of deep learning models in many areas such as image recognition [1], natural language processing [2], and speech recognition [3] has increased interest in these technologies. However, along with these advances, important questions regarding data privacy and security have emerged.

Machine learning models generally require large amounts of data, and much of this data may contain personal or sensitive information. This situation, especially in fields such as healthcare, finance, and social media, brings along risks to data privacy. Privacy breaches and data leaks not only threaten user security, but can also damage the reputation of organizations. One of the solutions developed to overcome these problems is federated learning, which was presented by McMahan et al. [4] in 2017. Federated learning is a method that performs learning processes in a distributed manner by keeping user data on local devices without creating a centralized data pool. This method both protects data privacy and ensures that machine learning and deep learning models are trained more securely. However, federated learning systems are not completely immune to attacks.

Threats to federated learning systems can particularly manifest in the form of poisoning [5], inference [6], and backdoor [7] attacks. In such attacks, malicious participants can harm the central model by manipulating their local models. The distributed nature of federated learning makes it harder to detect such attacks, which leads to increased security vulnerabilities.

Another type of attack that threatens federated learning systems is adversarial attacks [8]. Adversarial attacks aim to deceive the model by making small changes to the input data of machine learning and deep learning models that are imperceptible to the human eye. These attacks can particularly occur in the form of attacks on local models in federated learning systems. For example, an attacker can disrupt the learning process of the central model by making slight changes to the data on a local device. Adversarial attacks pose a great danger in critical areas such as autonomous vehicles, healthcare systems, and security applications.

One of the defense strategies developed against such threats is adversarial training [9], which is used to increase the robustness of machine learning and deep learning models. Adversarial training allows the model to be intentionally trained with adversarial examples during the training phase, thus making the model more resistant to such attacks. Federated adversarial training [10] is the application of this approach to federated learning systems. Federated adversarial training makes local models more secure by using adversarial examples on each local device and enables the fusion of models resistant to attacks in the central model. In this way, the central model becomes more robust against adversarial attacks while preserving the privacy advantages of the distributed system.

A preliminary version of this work presented in 2025 introduced the foundational Adaptive veRtex Mixup Federated Adversarial Training (ARM-FAT) algorithm and evaluated on a limited setup with a single aggregation method [11]. This manuscript significantly extends the prior work by: (1) expanding the experimental evaluation to include MNIST and Fashion-MNIST datasets, (2) integrating the FedProx aggregation algorithm to assess robustness in heterogeneous setups, (3) evaluating the algorithm's scalability across various deep learning architectures (Small CNN, Large CNN, VGG-8) and varying numbers of clients (20, 50, 100), and (4) providing a more comprehensive empirical analysis against diverse adversarial attacks. The main contributions of this study are summarized as follows:

- A Novel Federated Defense Mechanism: We propose ARM-FAT, a robust federated adversarial training algorithm that adaptively balances the trade-off between natural accuracy and adversarial robustness using a dynamic coefficient based on cosine similarity.
- Comprehensive Generalization Analysis: Unlike existing defense models tailored for specific threats, ARM-FAT is rigorously evaluated across a broad spectrum of adversarial attacks (PGD, FGSM, CW, BIM, and AutoAttack), demonstrating superior or highly competitive performance.
- Extensive Scalability & Ablation Studies: The validity and scalability of the proposed method are proven under both IID and non-IID data distributions, utilizing multiple datasets, diverse aggregation algorithms (including FedProx), and deep learning architectures with varying complexities and client densities.

The general description diagram of the system is given in Figure 1.

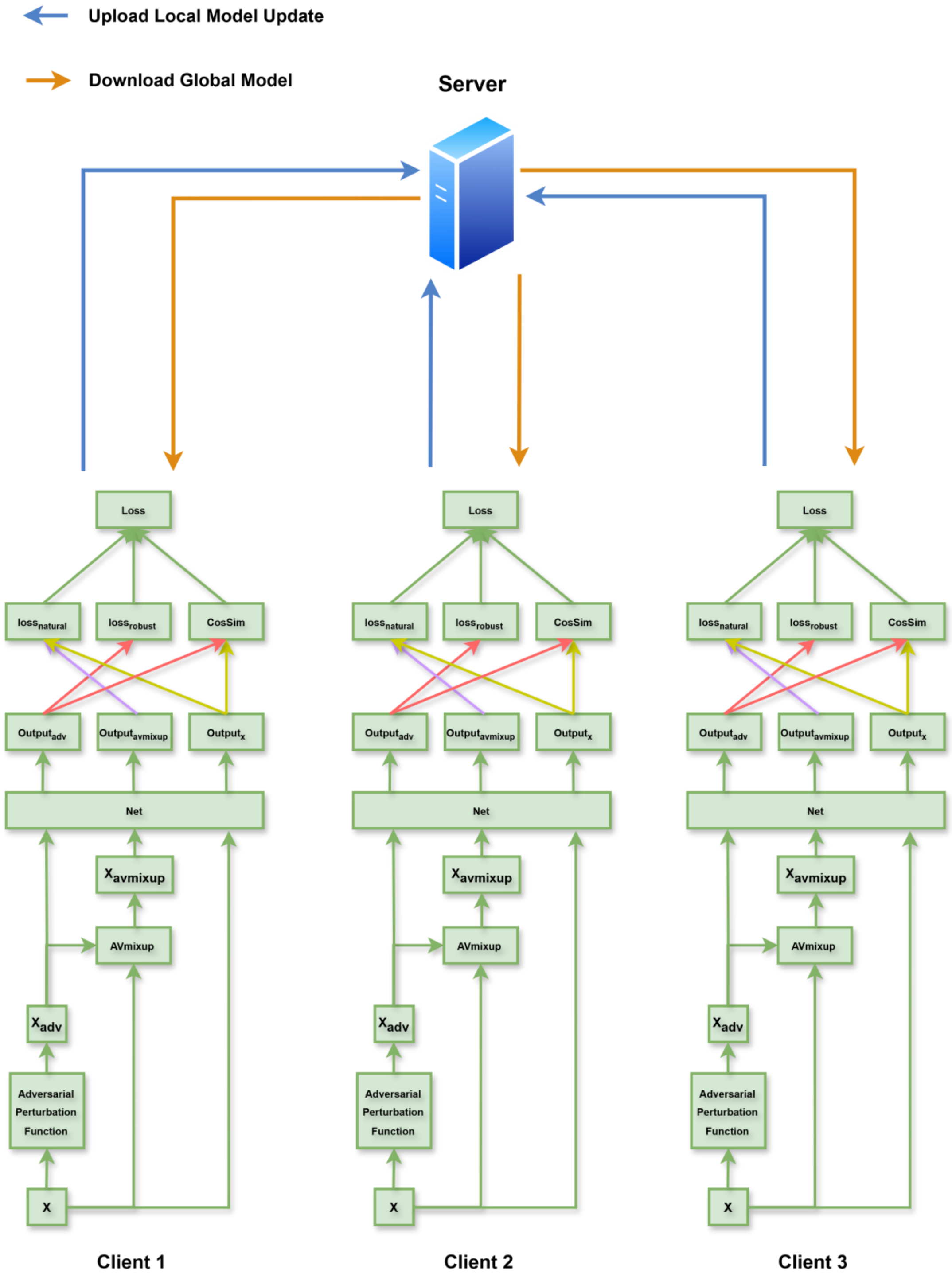

*Figure 1. Diagram with key highlights from the proposed ARM-FAT.*

## 2. Related Works

This section discusses the studies conducted in the literature on Federated Learning, Adversarial Attacks, Adversarial Training, and Federated Adversarial Training.

## 2.1. Federated Learning

The term federated learning was first introduced in 2017 by McMahan et al., and they proposed the FederatedAveraging (FedAvg) algorithm, which is the most fundamental algorithm in this field [4]. Li et al. proposed the FedProx algorithm to overcome the heterogeneity in federated networks [12]. Karimireddy et al. proposed the SCAFFOLD algorithm, which uses control variates to correct the drift caused by heterogeneity in local updates [13]. Li et al. proposed q-Fair Federated Learning (q-FFL), a new optimization objective inspired by fair resource allocation in wireless networks that promotes a fairer accuracy distribution among devices in federated networks, and developed q-FedAvg to solve this objective [14]. Reddi et al. proposed the FedAdagrad, FedAdam, and FedYogi algorithms and analyzed their convergence in the presence of heterogeneous data for general non-convex settings [15]. Federated learning is also being studied in many different fields such as healthcare [16-19], the Internet of Things [20-22], finance [23, 24], and communications [25, 26]. There are also studies on developing defenses against many attacks on federated learning, including model [27, 28] and data [29, 30] poisoning attacks, inference attacks [31, 32], and backdoor attacks [7, 33].

## 2.2. Adversarial Attacks

Adversarial attacks are applied to input images in the training data to generate adversarial examples from these images, and these generated examples reduce the performance of the deep learning model. Numerous adversarial attack methods have been developed in the literature. Goodfellow et al. proposed the Fast Gradient Sign Method (FGSM) attack, a single-step first-order approach aimed at causing the model to make incorrect predictions by adding a small perturbation to the input data [34]. Madry et al. proposed the Projected Gradient Descent (PGD) attack, which involves repeatedly applying the FGSM attack [35]. Additionally, the literature includes attacks such as CW proposed by Carlini and Wagner [36], AutoAttack (AA) proposed by Croce and Hein [37], Basic Iterative Method (BIM) proposed by Kurakin et al. [38], and Momentum Iterative Method (MIM) proposed by Dong et al. [39].

## 2.3. Adversarial Training

It is one of the most effective defense methods applied against adversarial attacks. There are many adversarial training methods in the literature. Madry et al. tried to achieve adversarial robustness by using the PGD attack as a reliable first-order adversary [35]. Zhang et al. proposed TRADES as a defense method to trade accuracy for robustness against adversaries [40]. Lee et al. proposed Adversarial Vertex mixup (AVmixup), a soft-label data augmentation approach, to better generalize adversarial robustness [41]. Wang et al. proposed the Misclassification Aware adveRsarial Training (MART) defense algorithm, which distinguishes between misclassified and correctly classified examples during training [42]. Kannan et al. proposed Logit Pairing, a method that encourages the logits of two example pairs to be similar, as well as two variants of Logit Pairing, namely Adversarial Logit Pairing (ALP) and Clean Logit Pairing (CLP) [43].

## 2.4. Federated Adversarial Training

There are many studies in the literature that combine federated learning and adversarial training. Zizzo et al. proposed the Federated Adversarial Training (FAT) protocol, which integrates both federated learning and adversarial training to reduce threats while preserving privacy during training [10]. Shah et al. proposed FedDynAT, which improves both natural and adversarial accuracy and significantly enhances convergence time by reducing model drift [44]. Hong et al. proposed a novel FL strategy that spreads adversarial robustness from resource-rich users (capable of adversarial training) to resource-poor users (incapable of adversarial training) during federated learning [45]. Zhang et al. proposed a new algorithm called Decision Boundary-based Federated Adversarial Training (DBFAT), consisting of local re-weighting and global regularization components to improve both the accuracy and robustness of FL systems [46]. Chen et al. investigated federated adversarial training (FAT) under skewed labels and label skewness, which lead to non-identical class probabilities and heterogeneous local models—a root cause of training instability and natural accuracy degradation. To address the instability, they proposed Calibrated FAT (CalFAT), which adaptively calibrates logits to balance classes [47]. Lee observed that in adversarial training, as classification performance on adversarial examples improves, classification performance on normal examples declines. To leverage this observation, they proposed an adaptive loss function selection scheme for FL clients based on whether they are under attack [48]. Catak and Kuzlu proposed a federated learning approach against adversarial attacks for spectrum sensing applications [49]. Bondok et al. used FL and adversarial training to address privacy and security concerns in smart grids [50][51]. Hallaji et al. proposed a defense mechanism based on adversarial training and label noise analysis to counter malicious actors disrupting federated networks using fake updates derived from adversarial data [52]. Luo et al. proposed a novel method called Ensemble Federated Adversarial Training (EFAT), providing an effective and robust federated training mechanism [53]. Zhang et al. introduced the concept of differential model distribution (DMD), where the server distributes distinct models to clients to address attack transferability and improve differential model robustness in FL systems. As a concrete implementation of DMD, they proposed the ARMOR framework, which uses differential adversarial training to prevent corrupted clients from launching white-box adversarial attacks against others [54]. Qiao et al. adopted federated adversarial training (FAT) to enhance FL models' robustness against adversarial example attacks. Under their FAT framework, they addressed the non-IID challenge by implementing a logit calibration strategy to improve model robustness under adversarial attacks [55]. Qiao et al. proposed FedAdv, a novel knowledge distillation-based federated adversarial training (FAT) framework, to improve FL model robustness against adversarial attacks in non-IID environments [56]. Çelik and Güllü emphasize that Federated Learning (FL) enables local training while preserving privacy in sensitive domains such as healthcare data. However, they highlight that FL systems may be vulnerable to adversarial attacks (AA). To address this issue, the authors propose Federated Adversarial Training (FAT). Experimental results on the MIT-BIH Arrhythmia dataset demonstrate that the FAT-based model is more robust against adversarial attacks, although it exhibits a slight decrease in performance on clean data. [57]

## 3. Problem Definition

In a standard federated learning setup, a central server coordinates the training process across K clients. The training data is distributed among these clients, and the model training is performed locally. The primary objective of federated learning is to minimize the global loss function, as defined in Equation 1.

$$\min_{w} f(w) = \sum_{k=1}^{K} \frac{n_k}{n} F_k(w). \tag{1}$$

Here, the global objective function is computed as the weighted sum of the local objective functions, where $n_k$ denotes the number of data samples on the $k$-th client, and $n$ is the total number of samples across all participating clients. Each client computes its empirical risk over its potentially heterogeneous local data distributions $D_k$, which is formulated as in Equation 2.

$$F_k(w) := \mathbb{E}_{x_k \sim D_k}[f_k(w; x_k)]. \tag{2}$$

Let $x$ denote the original clean input and $x^{adv}$ denote the corresponding adversarial example. An adversarial example is carefully crafted by adding a small, imperceptible perturbation $\delta$ to the original input $x$. This relationship can be expressed as in Equation 3.

$$x^{adv} = x + \delta \tag{3}$$

Let $y$ represents the true label of the input and $L$ denote the loss function used for the clients’ local updates. To generate effective adversarial examples, the attacker seeks to maximize the loss $L(w, x^{adv}, y)$. Consequently, adversarial training performs the clients’ local training into a min-max optimization problem, as given in Equation 4.

$$F_k(w) := \min \mathbb{E}_{x_k \sim D_k} \left[ \max_{\|x^{adv} - x\|_\infty \leq \delta} L\,(w, x^{adv}, y) \right]. \tag{4}$$

Here, the inner maximization problem aims to generate potent adversarial examples that yield a high loss, while the outer minimization problem optimizes the local model weights to reduce the training loss against these adversarial examples [46, 48].

Existing algorithms in the literature often fall short in providing comprehensive robustness against a diverse set of adversarial attacks. Furthermore, while some methods enhance adversarial defense, they frequently fail to maintain satisfactory performance on clean data. Motivated by this severe trade-off, we formulate the objective of this study: to develop an effective federated adversarial training algorithm that simultaneously fortifies defense mechanisms against various attacks and preserves high accuracy on clean data.

## 4. Method

Federated Learning (FL) inherently preserves data privacy by keeping training data on local devices; however, its distributed nature leaves it highly vulnerable to adversarial attacks that can severely jeopardize model reliability. Developing robust defense mechanisms against these threats is of critical importance. Currently, defense strategies tailored for FL are limited, with most being mere adaptations of traditional centralized adversarial training techniques. Furthermore, these existing methods typically suffer from a severe trade-off: they may excel against a specific type of attack but fail against others, or they significantly compromise the natural accuracy on clean data. Motivated by these critical limitations, this study addresses the existing gap by proposing a novel and highly adaptable defense mechanism named Adaptive veRtex Mixup Federated Adversarial Training (ARM-FAT). The ARM-FAT method, developed as part of this study, aims to improve performance by addressing and overcoming the limitations of adversarial training techniques. For this purpose, current academic studies on adversarial training were examined in depth, and particularly, the limitations and weaknesses of existing methods were analyzed and supported with experimental evaluations. A new algorithm was proposed to address the identified shortcomings. The experiments were conducted by adding a loss component representing adversarially corrupted data (robustness), a loss component representing clean data, a loss component from AVMixup, and a coefficient component that adaptively controls the loss component from AVMixup. As a result, the ARM-FAT algorithm was developed, offering higher-than-average performance compared to existing methods, performing well across different types of adversarial attacks without being dependent on specific attack types, and achieving high performance on clean data as well.

The ARM-FAT method is based on the AVmixup method proposed by Lee et al. [41]. The primary reason for choosing AVmixup as a reference method is its high performance and the fact that it is a technique in which new data and labels are generated to enhance learning. The inputs produced by AVmixup were used to compute the loss value representing clean data in the proposed method. Additionally, the loss value obtained from AVmixup was also used within the method. ARM-FAT includes a coefficient that adaptively controls the AVmixup-derived loss, as well as loss components representing robustness and clean data. Using the equation presented in Equation 5, a loss value representing clean data is obtained.

$$loss_{natural} = \lambda_1 CE\left(output_{\hat{x}_j}, y_j\right) + \lambda_2 NLL\left(output_{x_j}, y_j\right) \tag{5}$$

Here, $output_{\hat{x}_j}$ refers to the model output corresponding to $\hat{x}_j$ obtained from AVmixup, $output_{x_j}$ refers to the model output corresponding to the original input data $x_j$, and $y_j$ represents the original labels. $\lambda_1$ and $\lambda_2$ represent the weighting factors for the auxiliary loss terms. The CE denotes the cross-entropy loss, and NLL denotes the Negative Log-Likelihood loss. The formulations of these loss functions are given in Equations 6a and 6b.

$$CE = -\sum_{i=1}^{C} y_i \log \hat{y}_i \tag{6a}$$

$$NLL = -\log P(y_i \mid x_i; \theta) \tag{6b}$$

In Equation 6a, the cross-entropy loss is given. Here, $C$ denotes the number of classes, $y_i$ represents the true label for class $i$, and $\hat{y}_i$ represents the probability predicted by the model for class i. In Equation 6b, the Negative Log-Likelihood loss is presented. Here, $y_i$ is the true label of the $i$-th example, $x_i$ is the $i$-th input data, $\theta$ denotes the model parameters, and $P(y_i \mid x_i; \theta)$ is the probability predicted by the model for label $y_i$ given the input $x_i$.

Another component of the ARM-FAT method is the loss value representing robustness. The equation for calculating this value is given in Equation 7.

$$loss_{robust} = \lambda_3 CE\left(output_{x_j^{adv}}, y_j\right) \tag{7}$$

Here, $output_{x_j^{adv}}$ refers to the model output for the adversarial example $x_j^{adv}$, and $y_j$ represents the original labels. CE denotes the cross-entropy loss. $\lambda_3$ represent the weighting factors for the auxiliary loss terms.

The equation used to compute the loss value in the ARM-FAT method is given in Equation 8.

$$\begin{aligned} loss = {} & loss_{natural} \\ & + CosSim\left(output_{x_j}, output_{x_j^{adv}}\right) \times loss_{avmixup} \\ & + loss_{robust} \end{aligned} \tag{8}$$

Here, $loss_{natural}$ is the loss value obtained from Equation 5, $loss_{robust}$ is the loss value from Equation 7, and $loss_{avmixup}$ is the loss value derived from the AVmixup algorithm. $CosSim\left(output_{x_j}, output_{x_j^{adv}}\right)$ represents the value obtained from the $CosSim$ function between $output_{x_j}$ and $output_{x_j^{adv}}$. This value serves as the adaptive coefficient proposed by the ARM-FAT method. The loss function of the AVmixup algorithm ($loss_{avmixup}$) is presented in Equation 9, while the cosine similarity equation used in $CosSim$ is given in Equation 10.

$$CE(f(\hat{x}_j), \hat{y}_j) \tag{9}$$

Here, $CE$ denotes the cross-entropy loss. $f(\hat{x}_j)$ represents the model output corresponding to the input generated by the AVmixup method, and $\hat{y}_j$ denotes the label generated within the AVmixup method.

$$\text{Cosine Similarity} = \cos(\theta) = \frac{A \cdot B}{\|A\|\|B\|} \tag{10}$$

Here, $A$ and $B$ are vectors. $A \cdot B$ is the scalar product of the vectors. $\|A\|$ is the magnitude of vector $A$ and $\|B\|$ is the magnitude of vector $B$. Additionally, a clamp function is employed in $CosSim$ to ensure that the resulting values do not fall below 0, as defined in Equation 11.

$$\alpha = max\left(0, 1 - CosineSimilarity\left(output_{x_j}, output_{x_j^{adv}}\right)\right) \tag{11}$$

Here, $CosineSimilarity\left(output_{x_j}, output_{x_j^{adv}}\right)$ denotes the cosine similarity between the model outputs of the clean sample and the adversarial sample.

As demonstrated in Equation 8, ARM-FAT establishes a robust defence mechanism by simultaneously evaluating clean, adversarial, and synthetic examples. The integration of cosine similarity (CosSim), serves as a dynamic regularizer. It rewards instances where the model’s representations for clean and adversarial examples align, while applying a corrective penalty when they diverge. This mechanism effectively stabilizes the decision boundary and prevents abrupt deviations during training. Furthermore, by assigning adaptive, example-specific weights based on the severity of the adversarial perturbation, the model avoids the pitfall of treating all samples uniformly. This dynamic scaling is crucial for preventing robust overfitting and ensuring strong generalization across varying attack types.

**Algorithm 1** Local training of ARM-FAT

**Input:**
Client i, global parameters $\hat{\theta}$, local dataset $D_i$, local epoch number $E$, batch size n, adversarial perturbation function $\mathcal{G}$, model *Net*

**procedure** ClientUpdate

$\theta_i \leftarrow \hat{\theta}$

**for** local epoch = 1, $\cdots$ , $E$ **do**

**for** mini-batch $\{x_j, y_j\}_{j=1}^{n} \sim D_i$ **do**

$x_j^{adv} \leftarrow \mathcal{G}(x_j, y_j)$

$\hat{x}_j, \hat{y}_j, loss_{avmixup} \leftarrow AVmixup(x_j, y_j, x_j^{adv})$

$output_{\hat{x}_j} \leftarrow Net(\hat{x}_j)$

$output_{x_j} \leftarrow Net(x_j)$

$output_{x_j^{adv}} \leftarrow Net(x_j^{adv})$

$loss_{natural} \leftarrow \lambda_1 CE\left(output_{\hat{x}_j}, y_j\right) + \lambda_2 NLL\left(output_{x_j}, y_j\right)$

$loss_{robust} \leftarrow \lambda_3 CE\left(output_{x_j^{adv}}, y_j\right)$

$loss \leftarrow loss_{natural} + CosSim\left(output_{x_j}, output_{x_j^{adv}}\right) \times loss_{avmixup} + loss_{robust}$

$\theta_i \leftarrow \theta_i - \eta \nabla_{\theta_i} loss$

**end for**

**end for**

**return** $\theta_i$

**end procedure**

**function** $CosSim(output_{x_j}, output_{x_j^{adv}})$:

$similarity \leftarrow CosineSimilarity\left(output_{x_j}, output_{x_j^{adv}}\right)$

$similarity_{clamp} \leftarrow Clamp(input = 1 - similarity, min = 0)$

**return** $mean(similarity_{clamp}) / 2$

**end function**

Algorithm 1 details the local training procedure (*ClientUpdate*) of the proposed ARM-FAT method within the federated learning framework. At the beginning of each round, the selected client synchronizes its local model parameters with the global parameters $\theta$. During the local training phase, which spans $E$ epochs, the algorithm processes each mini-batch of the local dataset $D_i$. For every mini-batch, adversarial examples ($x_j^{adv}$) are generated using an adversarial attack function $\mathcal{G}$, such as Projected Gradient Descent (PGD). The original input data ($x_i$), corresponding labels ($y_i$), and the generated adversarial examples are then fed into the AVmixup algorithm to synthesize data ($\hat{x}_j$), labels ($\hat{y}_j$), and an initial loss value ($loss_{avmixup}$).

Subsequently, the deep learning model $Net$ processes the data generated by AVMixup, the original clean data, and the adversarial examples to produce their respective outputs ($output_{\hat{x}_j}, output_{x_j}, \text{and } output_{x_j^{adv}}$ ). To calculate the final objective, the method computes three distinct components:

1. *Clean Representation Loss ($loss_{natural}$):* A hybrid loss calculated to preserve the model's accuracy on clean data. It is obtained by adding the Negative Log-Likelihood (NLL) loss of the original data outputs to the Cross-Entropy (CE) loss of the AVmixup outputs, which is multiplied by a weight of $\lambda_1$.

2. *Robust Representation Loss ($loss_{robust}$):* A loss derived from the adversarial examples using the CE loss function (multiplied by a weight of $\lambda_3$) to enforce robustness and represent adversarial perturbations in the final objective.

3. *Adaptive Coefficient ($CosSim$):* The cosine similarity between the model outputs of the original data and the adversarial examples is computed. To eliminate negative values, a $1 -$ similarity structure is applied, and the values are constrained using a *Clamp* function to prevent them from falling below 0. By averaging the resulting matrix over its rows and columns and dividing by 2, a normalized scalar in the range of is obtained. This scalar dynamically scales; a lower similarity between clean and adversarial outputs yields a scalar closer to 1, while a higher similarity yields a scalar closer to 0.

Finally, the overall objective function is formulated by summing $loss_{natural}$, $loss_{robust}$, and the adaptively scaled $loss_{avmixup}$. The local model parameters are updated using this final loss value via gradient descent, and after completing the local epochs, the newly optimized parameters are transmitted back to the central server for aggregation.

## 5. Experimental Setup

This section details the comprehensive experimental framework designed to evaluate the proposed ARM-FAT method. It outlines the benchmark datasets, data distribution strategies (IID and non-IID), federated learning configurations, specific parameters for adversarial attacks and training baselines, and the deep learning architectures employed in our comparative analysis.

### 5.1. Datasets

To rigorously evaluate the efficacy of the proposed ARM-FAT method, we conducted extensive experiments using four widely adopted benchmark image datasets: MNIST [58], Fashion-MNIST [59], CIFAR-10 [60], and CIFAR-100 [60]. These datasets were specifically selected due to their prevalence in the federated learning and adversarial training literature, ensuring a fair and standardized comparison with existing baseline defense mechanisms. While our current empirical evaluation focuses primarily on image classification tasks, the underlying architecture of the proposed ARM-FAT framework is modality-agnostic; thus, it can be seamlessly extended to other data types, such as text and audio.

### 5.2. Data Distributions

In real-world federated learning environments, data partitioning across clients typically follows either an independent and identically distributed (IID) or a non-IID pattern. Under the IID setting, data samples are uniformly and randomly allocated across all clients, ensuring that each local dataset is a representative sample of the global distribution. Conversely, under the non-IID setting, local datasets suffer from severe class imbalances and varying sizes, which closely mimics practical FL scenarios.

To simulate this data heterogeneity, we employed a Dirichlet distribution with a concentration parameter of $\alpha=0.5$ to partition the datasets into non-IID subsets. Figure 2 illustrates the resulting non-IID data distributions across the clients for the CIFAR-10, MNIST, and Fashion-MNIST datasets. The distribution graph for the CIFAR-100 dataset is omitted for visual clarity, as representing the non-IID distribution of 100 distinct classes across clients within a single plot result in excessive visual clutter.

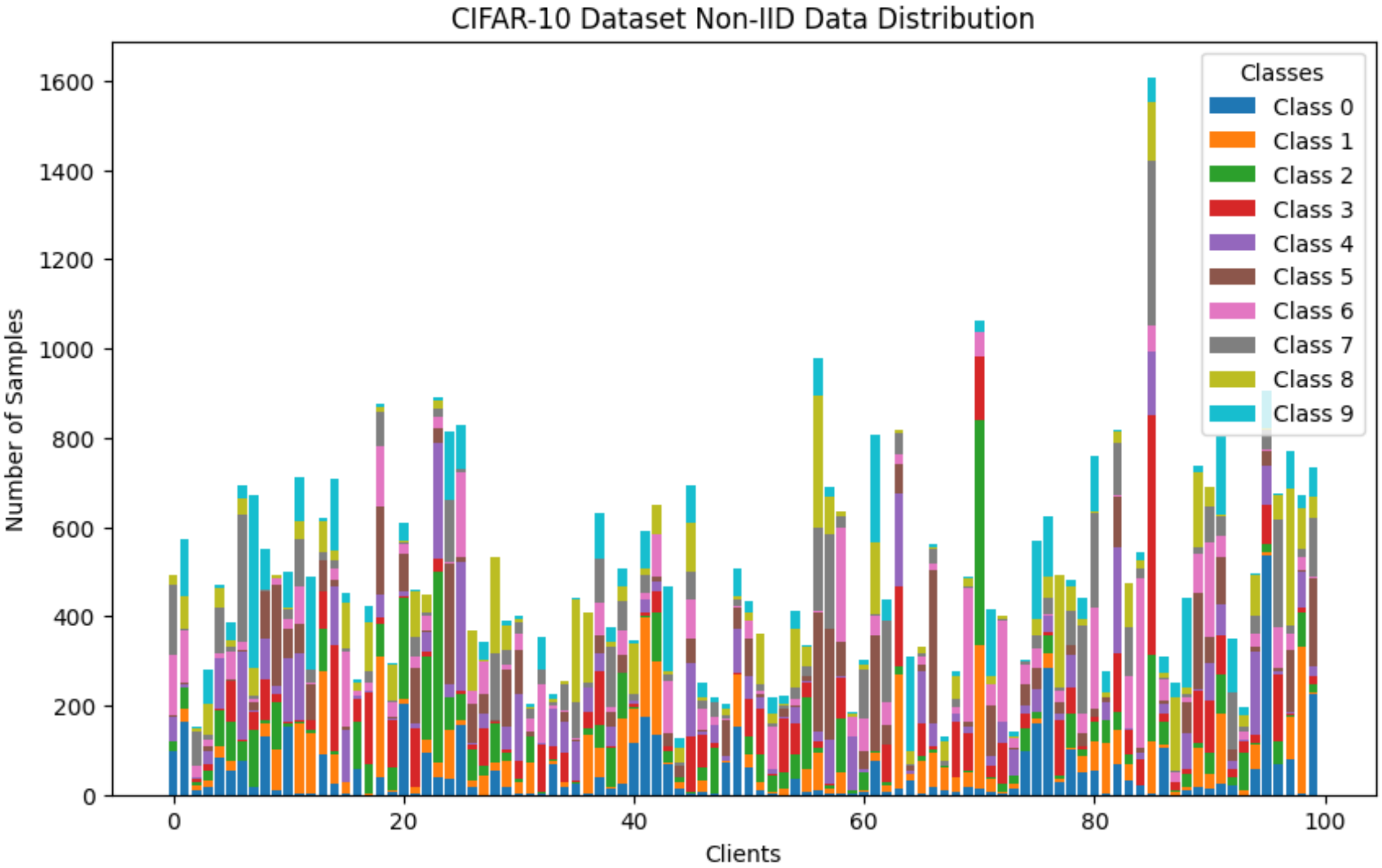

CIFAR-10 Dataset Non-IID Data Distribution
Number of Samples
0
200
400
600
800
1000
1200
1400
1600
Clients
0
20
40
60
80
100
Classes
Class 0
Class 1
Class 2
Class 3
Class 4
Class 5
Class 6
Class 7
Class 8
Class 9

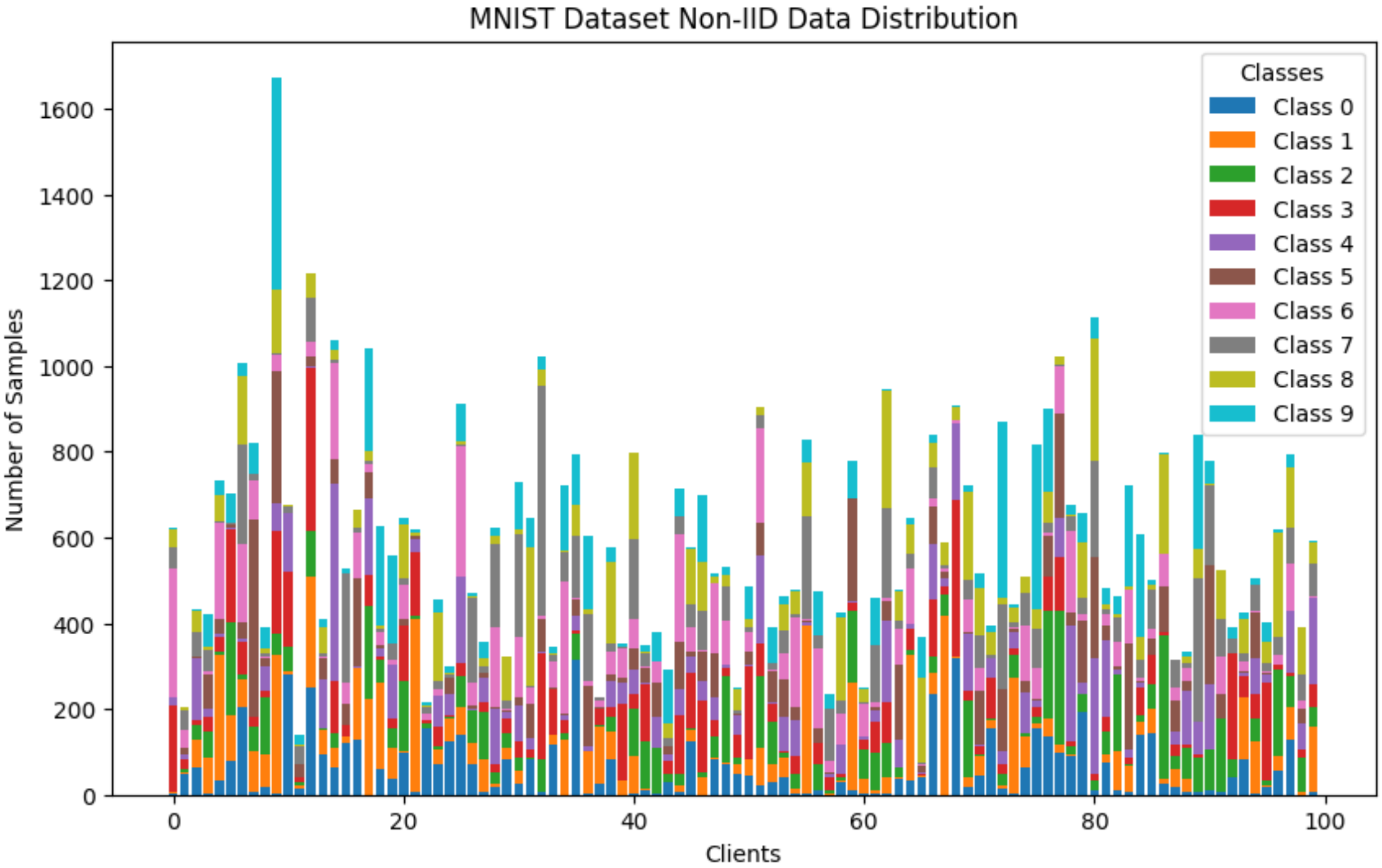

MNIST Dataset Non-IID Data Distribution
Number of Samples
0
200
400
600
800
1000
1200
1400
1600
Clients
0
20
40
60
80
100
Classes
Class 0
Class 1
Class 2
Class 3
Class 4
Class 5
Class 6
Class 7
Class 8
Class 9

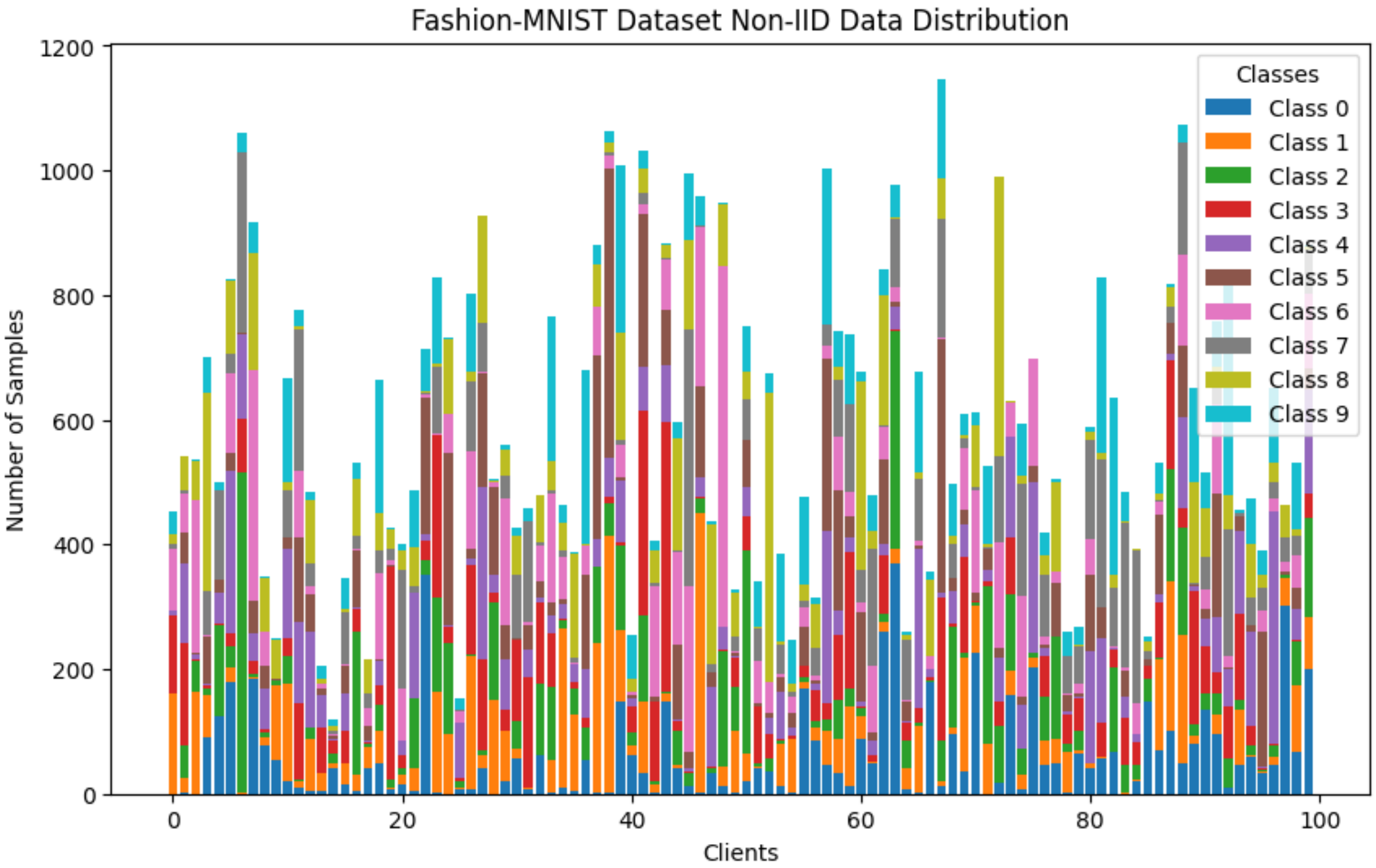

*Figure 2. Non-IID data distributions of datasets*

## 5.3. Federated Learning Settings

The federated learning environment was configured to execute for 50 rounds across all experiments. During each round, a random fraction (10%) of the total available clients was selected to participate in the training process. The selected clients performed local training for $E = 3$ epochs before transmitting their updated parameters back to the central server.

For server-side aggregation, FederatedAveraging (FedAvg) was employed as the primary algorithm. As the most fundamental and widely adopted baseline in the FL literature, utilizing FedAvg ensures an unbiased and standardized comparison of the adversarial defense methods without introducing additional algorithmic complexity. Furthermore, to evaluate the methods’ robustness under high data heterogeneity, the FedProx aggregation algorithm was integrated into specific experimental setups. At the end of each round, the aggregated global model was evaluated against a centralized test set. Any further experiment-specific configurations, such as varying the total number of clients or deep learning architectures, are detailed in their respective subsections.

## 5.4. Adversarial Attack Settings

Adversarial attacks were implemented during both the training and testing phases of the federated learning process. To ensure a comprehensive and standardized robustness evaluation, we employed a diverse suite of widely recognized adversarial attacks: Projected Gradient Descent (PGD), Fast Gradient Sign Method (FGSM), Carlini & Wagner (CW), Basic Iterative Method (BIM), and AutoAttack (AA).

During the local adversarial training phase across all experiments, exclusively the PGD attack was utilized to generate adversarial examples. The parameters for the training PGD were strictly configured with a maximum perturbation of $\epsilon = 8/255$, a step size of $\alpha = 2/255$, and the number of steps to 10.

For the testing and evaluation phase, the robustness of the aggregated global models was assessed against the aforementioned attacks using the following specific hyperparameter configurations:

- **PGD and BIM:** The maximum perturbation was set to $\epsilon = 8/255$, with a step size of $\alpha = 2/255$ distributed over 20 iterations.
- **FGSM:** Applied as a single-step attack with a maximum perturbation constraint of $\epsilon = 8/255$.
- **CW:** Optimized using the $L_2$ distance metric, with the constant set to $c = 1$, learning rate to $lr = 0.01$, kappa value to 0, and executed over 20 optimization steps.
- **AutoAttack (AA):** Configured with the $L_\infty$ norm constraint, a maximum perturbation of $\epsilon = 8/255$, the standard *rand* version, and the $n_classes$ parameter dynamically adapted to the respective dataset’s total class count.

## 5.5. Adversarial Training Settings

To rigorously benchmark the proposed ARM-FAT framework, its performance was evaluated against four state-of-the-art adversarial training baselines: TRADES, MART, AVmixup, and PGD-AT. The hyperparameters for these baselines were carefully selected based on established conventions in the literature to ensure a fair and standardized comparison. Specifically, the AVmixup algorithm, both as a standalone baseline and as an underlying component within ARM-FAT, was configured with $\gamma = 2$, $\lambda_1 = 0.5$, and $\lambda_2 = 0.7$. For the TRADES and MART algorithms, the regularization parameters were set to $\beta = 1$ and $\beta = 5$, respectively, across all experimental scenarios. For the proposed ARM-FAT method, the values of $\lambda_1$, $\lambda_2$, and $\lambda_3$ were set to 2, 1, and 2, respectively, as these values yielded the best performance.

## 5.6. Deep Learning Architectures

To validate the scalability and generalizability of the proposed defense mechanism, experiments were conducted using deep learning architectures of varying complexities. The architectural configurations were tailored to the specific datasets as follows:

- CIFAR-10: Evaluated across three distinct models to test structural scalability: a Small CNN (62,458 parameters), a Large CNN (583,242 parameters), and a VGG-8 [61] network (3,248,202 parameters).
- CIFAR-100: Trained on a customized CNN architecture comprising 628,452 parameters to handle the more complex 100-class structure.
- MNIST and Fashion-MNIST: Trained on a lightweight CNN architecture consisting of 44,878 parameters.

The Adam optimizer was consistently utilized across all architectures. For the standard FL (Non-AT) and PGD-AT models, the standard Cross-Entropy (CE) loss function was optimized. Conversely, for the advanced adversarial training methods (TRADES, MART, AVmixup, and the proposed ARM-FAT), their respective custom loss formulations were directly employed as the objective functions. Across all datasets and models, the batch size was strictly set to 64 during local training and 512 for the global evaluation phase.

## 5.7. Development Tools

The experiments were conducted in the Python programming language. The Flower [62] library was used to create the FL environment, the PyTorch [63] library was used to build deep learning architectures, and the torchattacks [64] library was used to generate adversarial attacks. The experiments were performed on a device with an AMD Ryzen 5600H processor, 16 GB RAM, and an NVIDIA GeForce RTX 3050 graphics card.

# 6. Experimental Results

This section presents a comprehensive empirical evaluation of the proposed ARM-FAT framework against state-of-the-art adversarial training baselines. The performance of the models is rigorously assessed across multiple dimensions: diverse datasets and data distributions (Section 6.1), alternative server-side aggregation algorithms (Section 6.2), varying deep learning architectural complexities (Section 6.3), and varying client densities (Section 6.4).

In all reported tables, Clean Accuracy denotes the model’s performance on the original, unperturbed test data, whereas Robust Accuracy refers to the model’s resilience against specific adversarial attacks (PGD, FGSM, CW, BIM, and AA). To facilitate comparative analysis, the highest accuracy values in the tables are highlighted in bold, and the second-highest values are indicated in italics.

## 6.1. Comprehensive Evaluation Across Diverse Datasets

In this subsection, the robustness of ARM-FAT is evaluated onthe MNIST, Fashion-MNIST, CIFAR-10, and CIFAR-100 datasets under both IID and non-IID settings. To isolate the impact of the adversarial defense mechanisms without introducing additional aggregation complexities, the standard FedAvg algorithm is utilized. In all experiments, the number of clients was set to 100. In each round, only 10 of the clients participated in training. Training lasted for 50 rounds. The clients participating in training performed 3 epochs of training in each round. For the CIFAR-10 dataset, the “Large CNN” architecture was used as the deep learning architecture in this section. Furthermore, a baseline model trained without any adversarial defense (denoted as Non-AT) is included solely to demonstrate the severe vulnerability of standard federated learning models. The results are systematically presented as follows: Table 1 reports the final accuracies at the 50th round, Table 2 provides the average accuracies across all rounds to indicate training stability, and Table 3 summarizes the mean of these evaluations.

- Performance on the MNIST Dataset: As observed in Tables 1 and 2, under the IID setting, ARM-FAT demonstrates superior resilience against the sophisticated AA and CW attacks. Although baselines like PGD-AT and TRADES achieve the highest accuracies against specific perturbations (e.g., PGD or FGSM), they suffer from severe performance degradation against other attacks, indicating a lack of generalized robustness. In contrast, ARM-FAT maintains a highly competitive and balanced performance across all attack vectors. Notably, by integrating the adaptive cosine similarity coefficient, ARM-FAT successfully mitigates the inherent vulnerability of the baseline AVmixup method against BIM attacks, elevating the robust accuracy to a highly competitive level. Under the non-IID setting, the data heterogeneity slightly limits the model's final round (Table 1) performance against BIM attacks; however, when evaluating the overall training stability across all rounds (Table 2), ARM-FAT systematically tracks or outperforms the best-performing baselines, proving its adaptability to skewed data distributions.

- Performance on the Fashion-MNIST Dataset: For the Fashion-MNIST dataset under the IID distribution, ARM-FAT systematically outperforms the baselines on clean data, as well as against CW, BIM, and AA attacks. The strategic combination of the adaptive cosine similarity with the Cross-Entropy (CE) and Negative Log-Likelihood (NLL) components effectively nullifies the impact of these specific attacks. Against PGD and FGSM attacks, ARM-FAT closely follows the performance of PGD-AT, significantly improving upon its baseline AVmixup framework. Under the non-IID setting, the proposed method exhibits remarkable superiority against AA and CW attacks across both tables. Although the severe data imbalance in the final round causes minor fluctuations against PGD and FGSM, the overall mean performance confirms that ARM-FAT rapidly recovers and maintains a robust defense profile that closely rivals the top-performing specialized baselines.
- Performance on the CIFAR-10 Dataset: Under the IID setting, ARM-FAT effectively captures the complex color features of the CIFAR-10 dataset, largely due to its integrated CE and NLL components, thereby achieving the highest clean accuracy among all defense methods. Furthermore, it demonstrates superior robustness against BIM and AA attacks. Against PGD and FGSM, it closely tracks the performance of the specialized PGD-AT, while remaining highly competitive against CW attacks. The true adaptability of ARM-FAT becomes evident under the non-IID distribution. It systematically outperforms all baseline methods on clean data, as well as against CW, BIM, and AA attacks. Interestingly, the severe data heterogeneity significantly deteriorates the performance of several baselines, allowing the standard Non-AT model to occasionally catch up or even surpass them on specific attacks. In contrast, ARM-FAT proves its exceptional generalization capabilities, successfully mitigating the negative impacts of skewed data distributions and maintaining high robustness across a wide spectrum of adversarial threats.
- Performance on the Complex CIFAR-100 Dataset: Scaling up to the more complex 100-class structure of CIFAR-100 under the IID setting, ARM-FAT consistently ranks as either the best or the second-best defense mechanism across all evaluation metrics. It exhibits the highest resilience against CW, BIM, and AA attacks. Notably, when assessing overall training stability (Table 2), ARM-FAT even surpasses PGD-AT against PGD attacks. This consistent top-tier performance highlights ARM-FAT as the most balanced defense method for high-dimensional classification tasks. Under the highly challenging scenario of non-IID data distribution combined with 100 classes, the baseline algorithms severely struggle to maintain their robustness. Conversely, ARM-FAT demonstrates absolute superiority, achieving the highest accuracies across all data types—both clean and adversarially perturbed. This performance underscores its unparalleled capacity to handle extreme data heterogeneity and structural complexity simultaneously.

- Overall Training Stability and Generalization (Table 3): To provide a holistic view of the defense mechanisms, Table 3 aggregates the final round performances (from Table 1) and the mean accuracies across all rounds (from Table 2). The empirical evidence overwhelmingly establishes ARM-FAT as the most robust and stable framework. With the sole exception of the final round performance on the non-IID Fashion-MNIST dataset, ARM-FAT consistently achieves the highest overall average accuracies across all datasets, distribution settings, and attack vectors. This comprehensive success confirms that ARM-FAT is not merely overfitted to a specific threat, but rather provides a universally applicable, highly balanced, and reliable defense mechanism for federated learning environments.

*TABLE 1. The clean and robust accuracy values obtained at the 50th round on all datasets under IID and Non-IID distributions (%)*

| | | IID | | | | | | Non-IID | | | | | |
|---|---|---|---|---|---|---|---|---|---|---|---|---|---|
| Dataset | Method | Clean | PGD | FGSM | CW | BIM | AA | Clean | PGD | FGSM | CW | BIM | AA |
| MNIST | Non-AT | 98.78 | 11.46 | 11.50 | 11.49 | 27.16 | 11.45 | 95.12 | 16.39 | 16.74 | 16.60 | 66.83 | 16.02 |
| | PGD-AT | 81.94 | **98.54** | **98.70** | 81.47 | 73.93 | 81.43 | 64.82 | **94.40** | **94.79** | 63.57 | 78.34 | 63.33 |
| | MART | *98.72* | 93.68 | 93.92 | 93.67 | **97.29** | 93.26 | *92.05* | 81.44 | 82.13 | *78.84* | *89.33* | *77.80* |
| | TRADES | **98.80** | 61.13 | 61.98 | 62.11 | *95.17* | 60.64 | **94.23** | 66.52 | 67.48 | 65.93 | 89.02 | 64.37 |
| | AVmixup | 98.51 | 97.57 | 97.83 | *97.39* | 57.86 | *97.22* | 84.53 | 76.25 | 77.51 | 68.97 | **92.81** | 67.28 |
| | ARM-FAT | 98.63 | *98* | *98.14* | **97.66** | 85.52 | **97.59** | 90.80 | *89.97* | *90.30* | **85.49** | 83.33 | **84.96** |
| Fashion-MNIST | Non-AT | 88.81 | 12.52 | 29.84 | 32.86 | 74.13 | 11.93 | 64.18 | 9.90 | 9.99 | 9.58 | 59.35 | 9.49 |
| | PGD-AT | 51.76 | **74.13** | **80.48** | 42.80 | 48.26 | 43.22 | 36.25 | **40.64** | **47.97** | 26.11 | 28.37 | 20.97 |
| | MART | 81.65 | 63.11 | 69.28 | 58.72 | 76.58 | 57.89 | *51.38* | 29.29 | 36.12 | **31.37** | 45.09 | *23.80* |
| | TRADES | *86.86* | 57.37 | 65.86 | 60.15 | 80.64 | 54.85 | **58.93** | 10.04 | 10.06 | 9.59 | **55.51** | 9.55 |
| | AVmixup | 86.75 | 70.17 | 77.11 | *68.15* | *81.81* | *68* | 49.20 | *30.21* | *43.81* | 29.59 | *45.12* | 18.93 |
| | ARM-FAT | **87.55** | *71.88* | *78.19* | **69.81** | **83.25** | **70.54** | 48.69 | 30.16 | 36.76 | *30.65* | 43.94 | **23.98** |
| CIFAR-10 | Non-AT | 68.97 | 0.43 | 13.30 | 4.18 | 13.07 | 0.48 | 41.71 | 2.78 | 11.28 | 16.25 | 11.84 | 1.83 |
| | PGD-AT | 24.47 | **39.86** | **48.05** | 16.43 | 22.09 | 13.39 | 12.24 | **17.26** | **21.80** | 8.40 | 11.13 | 6.53 |
| | MART | 47.84 | 28.09 | 33.12 | 27.53 | 39.62 | 19.10 | 15.98 | 8.88 | 10.55 | 8.41 | 11.85 | 6.31 |
| | TRADES | *63.40* | 23.43 | 33.21 | 33.40 | 43.73 | 19.40 | *27.63* | 10.47 | 17.13 | *17.97* | *16.69* | *7.57* |
| | AVmixup | 60.85 | 34.07 | 42 | **47.51** | *48.89* | *29.91* | 14.07 | 10.47 | 11.02 | 3.81 | 12.90 | 3.26 |
| | ARM-FAT | **64.52** | *35.71* | *43* | *43.04* | **51.31** | **30.87** | **31.52** | *15.72* | *19.81* | **21.46** | **23.40** | **13** |
| CIFAR-100 | Non-AT | 32.97 | 0.33 | 5.83 | 10.90 | 4.11 | 0.18 | 25.35 | 0.87 | 5.62 | 8.85 | 6.56 | 0.54 |
| | PGD-AT | 4.90 | **15.90** | **20.24** | 3.23 | 4.25 | 2.48 | 5.13 | *11.69* | *13.91* | 3.12 | 4.54 | 2.46 |
| | MART | 10.43 | 6.93 | 7.27 | 5.36 | 9.01 | 3.87 | 5.97 | 3.69 | 3.96 | 3.44 | 5.41 | 2.82 |
| | TRADES | *29.04* | 7.43 | 12.02 | 14.26 | 16.34 | 5.05 | *19.62* | 4.88 | 8.31 | *9.56* | *11.1* | 3.37 |
| | AVmixup | 23.97 | 13.24 | 15.43 | *16.32* | *19.31* | *10.02* | 13.26 | 8.38 | 9.33 | 9.32 | 10.92 | *6.53* |
| | ARM-FAT | **29.84** | *14.87* | *17.88* | **19.21** | **22.13** | **11.28** | **22.02** | **12.36** | **14.07** | **15.26** | **16.52** | **9.92** |

*TABLE 2. The averages of clean and robust accuracy values obtained over all rounds on all datasets under IID and Non-IID distributions (%)*

| | | IID | | | | | | Non-IID | | | | | |
|---|---|---|---|---|---|---|---|---|---|---|---|---|---|
| Dataset | Method | Clean | PGD | FGSM | CW | BIM | AA | Clean | PGD | FGSM | CW | BIM | AA |
| MNIST | Non-AT | 96.34 | 11.99 | 12.07 | 11.95 | 23.71 | 11.94 | 87.90 | 21.81 | 22.40 | 22.17 | 53.52 | 21.30 |
| | PGD-AT | 74.95 | **95.37** | **95.55** | 73.64 | 65.93 | 73.70 | 65.14 | **87.48** | **88.10** | 63.03 | 79.67 | 62.65 |
| | MART | 96.12 | 87.60 | 87.99 | 86.73 | **93.49** | 86.73 | 86.18 | 69.17 | 69.76 | *67.46* | **81.11** | *66.49* |
| | TRADES | **96.41** | 60.50 | 61.37 | 60.64 | *90.66* | 59.91 | **87.84** | 56.32 | 57 | 55.85 | 77.30 | 54.69 |
| | AVmixup | 95.26 | 93.84 | 94.20 | *92.83* | 60.25 | *93.11* | 75.62 | 65.98 | 66.95 | 59.01 | 80.07 | 57.80 |
| | ARM-FAT | *96.13* | *94.71* | *94.95* | **93.98** | 82.76 | **94.16** | *87.72* | *78.75* | *79.22* | **76.70** | *80.94* | **75.87** |
| Fashion-MNIST | Non-AT | 84.81 | 10.65 | 20.85 | 20.82 | 71.81 | 10.05 | 61.02 | 8.13 | 11.46 | 10.32 | 53.80 | 6.69 |
| | PGD-AT | 53.09 | **69.20** | **75.04** | 42.41 | 49.34 | 43.79 | 36.38 | **38.61** | **45.19** | 29.16 | 29.85 | 23.47 |
| | MART | 77.93 | 61.45 | 67.65 | 56.26 | 72.62 | 56.52 | 46.51 | 29.55 | 35.18 | *32.21* | 40.03 | *24.59* |
| | TRADES | *83.42* | 53.56 | 61.96 | 51.17 | *76.84* | 50.96 | **58.23** | 9.19 | 12.25 | 10.83 | **52.50** | 7.54 |
| | AVmixup | 81.98 | 64.97 | 72.39 | *58.69* | 76.75 | *62.47* | 50.74 | 27.36 | 37.24 | 28.44 | 44.56 | 19.04 |
| | ARM-FAT | **83.73** | *67.48* | *73.86* | **61.72** | **78.80** | **65.85** | *54.14* | *35.60* | *42.18* | **40.60** | *47.42* | **30.88** |
| CIFAR-10 | Non-AT | 61.33 | 1.54 | 13.95 | 3.43 | 13.05 | 1.17 | 35 | 5.18 | 13.26 | 15.24 | 13.78 | 3.39 |
| | PGD-AT | 25.19 | **34.64** | **41.47** | 16.18 | 22.21 | 13.24 | *13.93* | **15.63** | **18.48** | 9.88 | 12.43 | 8.49 |
| | MART | 39.94 | 24.72 | 28.21 | 22.53 | 33.24 | 16.48 | 11.27 | 8.19 | 9.19 | 8.45 | 9.23 | 6.91 |
| | TRADES | *55.13* | 19.57 | 29.37 | 25.86 | 35.80 | 15.29 | 23 | 10.84 | 15.01 | *15.09* | *15.64* | *8.56* |
| | AVmixup | 51.57 | 29.15 | 35.89 | **37.50** | *40.54* | *24.34* | 12.05 | 10.32 | 10.99 | 5.06 | 11.01 | 4.63 |
| | ARM-FAT | **56.45** | *31.77* | *38.47* | *36.53* | **44.10** | **26.52** | **24.76** | *14.28* | *17.09* | **18.25** | **18.92** | **12.38** |
| CIFAR-100 | Non-AT | 25.20 | 0.52 | 4.78 | 7.74 | 4.64 | 0.28 | 17.51 | 1.25 | 4.19 | 5.43 | 5.99 | 0.84 |
| | PGD-AT | 4.52 | *11.61* | **14.36** | 2.88 | 3.86 | 2.23 | 4.64 | *8.26* | *9.63* | 2.77 | 4.06 | 2.16 |
| | MART | 7.96 | 5.92 | 6.25 | 5.05 | 6.89 | 3.70 | 4.15 | 2.69 | 2.89 | 2.51 | 3.69 | 2.01 |
| | TRADES | **22.88** | 4.81 | 8.77 | 9.77 | 12.16 | 2.92 | *14.14* | 2.92 | 5.57 | *6.19* | *7.55* | 1.92 |
| | AVmixup | 16.29 | 9.56 | 11.08 | *10.78* | *12.90* | *6.98* | 8.36 | 5.40 | 5.93 | 5.91 | 6.83 | *4.24* |
| | ARM-FAT | *22.23* | **11.78** | *13.94* | **14.31** | **16.36** | **8.66** | **15.85** | **8.74** | **10.21** | **10.66** | **12.04** | **6.85** |

*TABLE 3. The averages of the results obtained in TABLE 1 and TABLE 2 (%)*

| | | IID | | Non-IID | |
|---|---|---|---|---|---|
| Dataset | Method | Average of 50th Rounds | Mean of Means | Average of 50th Rounds | Mean of Means |
| MNIST | Non-AT | 28.64 | 28 | 37.95 | 38.18 |
| | PGD-AT | 86 | 79.86 | 76.54 | *74.35* |
| | MART | *95.09* | *89.78* | *83.60* | 73.36 |
| | TRADES | 73.31 | 71.58 | 74.59 | 64.83 |
| | AVmixup | 91.06 | 88.25 | 77.89 | 67.57 |
| | ARM-FAT | **95.92** | **92.78** | **87.48** | **79.87** |
| Fashion-MNIST | Non-AT | 41.68 | 36.50 | 27.08 | 25.24 |
| | PGD-AT | 56.78 | 55.48 | 33.39 | 33.78 |
| | MART | 67.87 | 65.41 | **36.18** | *34.68* |
| | TRADES | 67.62 | 62.99 | 25.61 | 25.09 |
| | AVmixup | *75.33* | *69.54* | *36.14* | 34.56 |
| | ARM-FAT | **76.87** | **71.91** | 35.70 | **41.80** |
| CIFAR-10 | Non-AT | 16.74 | 15.75 | 14.28 | 14.31 |
| | PGD-AT | 27.38 | 25.49 | 12.89 | 13.14 |
| | MART | 32.55 | 27.52 | 10.33 | 8.87 |
| | TRADES | 36.10 | 30.17 | *16.24* | *14.69* |
| | AVmixup | *43.87* | *36.50* | 9.26 | 9.01 |
| | ARM-FAT | **44.74** | **38.97** | **20.82** | **17.61** |
| CIFAR-100 | Non-AT | 9.05 | 7.19 | 7.97 | 5.87 |
| | PGD-AT | 8.50 | 6.58 | 6.81 | 5.25 |
| | MART | 7.15 | 5.96 | 4.22 | 2.99 |
| | TRADES | 14.02 | 10.22 | 9.47 | *6.38* |
| | AVmixup | *16.38* | *11.27* | *9.62* | 6.11 |
| | ARM-FAT | **19.20** | **14.55** | **15.03** | **10.73** |

## 6.2. Evaluation with the FedProx Aggregation Algorithm

To ensure that the proposed ARM-FAT framework is not strictly dependent on a specific aggregation method, its compatibility and robustness were further evaluated using the FedProx algorithm on the CIFAR-10 dataset (employing the Large CNN architecture). For this setup, the proximal term parameter ($\mu$) was set to 1. Unlike the previous experiments relying on FedAvg, this scenario tests the models’ ability to maintain adversarial robustness when a proximal regularization restricts local updates. The standard Non-AT model is excluded in this phase, focusing strictly on benchmarking the advanced defense mechanisms. Tables 4, 5, and 6 systematically present the final round performances, the training stability across all rounds, and the overall mean accuracies, respectively.

The empirical results demonstrate that ARM-FAT integrates with the FedProx algorithm while preserving its generalization capabilities. Specifically, ARM-FAT exhibits the highest resilience against the sophisticated AA attack across all metrics. Against PGD perturbations, it closely trails the specialized PGD-AT model, validating its strong and consistent defense profile. Furthermore, when evaluating the overall training stability (Table 5), ARM-FAT successfully outperforms all baselines on both clean data and data subjected to CW attacks.

Most notably, the holistic evaluation presented in Table 6 confirms that ARM-FAT achieves the highest overall average accuracy across all evaluated data types and attacks. This clearly substantiates that the proposed method maintains its top-tier, balanced defense standard irrespective of the underlying server-side aggregation algorithm.

*TABLE 4. Clean and robust accuracy values obtained at the 50th round on the CIFAR-10 dataset and FedProx algorithm (%)*

| Method | Clean | PGD | CW | AA |
| --- | --- | --- | --- | --- |
| PGD-AT | 25.79 | **40.09** | 19.28 | 15.83 |
| MART | 47.50 | 26.27 | 24.75 | 17.73 |
| TRADES | **64.76** | 21.64 | 28.56 | 17.45 |
| AVmixup | 59.67 | 34 | **45.53** | 29.14 |
| ARM-FAT | *63.28* | *34.58* | *41.81* | **29.40** |

*TABLE 5. The averages of clean and robust accuracy values obtained over all rounds on the CIFAR-10 dataset and FedProx algorithm (%)*

| Method | Clean | PGD | CW | AA |
| --- | --- | --- | --- | --- |
| PGD-AT | 23.98 | **34.65** | 16.38 | 13.68 |
| MART | 39.78 | 23.60 | 21.42 | 15.73 |
| TRADES | 57.23 | 19.08 | 24.02 | 14.71 |
| AVmixup | *49.27* | 28.79 | *34.35* | *23.21* |
| ARM-FAT | **54.90** | *31.16* | **34.66** | **25.06** |

*TABLE 6. The averages of the results obtained in Table 4 and Table 5 (%)*

| Method | Average of 50th Rounds | Mean of Means |
| --- | --- | --- |
| PGD-AT | 25.25 | 22.17 |
| MART | 29.06 | 25.13 |
| TRADES | 33.10 | 28.76 |
| AVmixup | *42.09* | *33.91* |
| ARM-FAT | **42.27** | **36.45** |

## 6.3. Evaluation Across Diverse Deep Learning Architectures

To validate the structural scalability and generalizability of the proposed defense mechanism, ARM-FAT was evaluated across deep learning architectures of varying complexities: Small CNN, Large CNN, and VGG-8. This ablation study was conducted on the CIFAR-10 dataset under an IID setting, utilizing the standard FedAvg aggregation algorithm. The robustness of these models was specifically tested against PGD and CW attacks, as well as on clean data. Tables 7, 8, and 9 systematically present the final round performances, the training stability across all rounds, and the overall mean accuracies, respectively.

The empirical results confirm that ARM-FAT maintains a robust defense profile regardless of the underlying network capacity. For the lightweight Small CNN architecture, ARM-FAT demonstrates highly competitive performance against clean data and CW attacks, although its resistance to PGD perturbations falls slightly behind the specialized PGD-AT. However, as the network capacity increases with the Large CNN and VGG-8 architectures, the performance of ARM-FAT scales impressively. Specifically, with the Large CNN, ARM-FAT achieves the highest clean accuracy in the final round and the highest robustness against CW attacks across the entire training process. Similarly, when deployed on the deeper VGG-8 network, ARM-FAT consistently ranks as either the best or the second-best defense method, exhibiting exceptional performance on clean data.

The evaluation in Table 9 further highlights this structural scalability. ARM-FAT secures the highest overall average accuracy when utilizing the Large CNN architecture and consistently delivers top-tier performance with both the Small CNN and VGG-8 models. This consistent empirical success proves that the adaptive regularization mechanism of ARM-FAT is not constrained by model depth or parameter count, offering a highly scalable defense solution for varying federated learning deployments.

*TABLE 7. Clean and robust accuracy values obtained at the 50th round on the CIFAR-10 dataset using different architectures (%)*

| | Small CNN | | | Large CNN | | | VGG-8 | | |
|---|---|---|---|---|---|---|---|---|---|
| Method | Clean | PGD | CW | Clean | PGD | CW | Clean | PGD | CW |
| PGD-AT | 27.66 | **32.72** | 16.88 | 27.05 | **39.89** | 17.98 | 31.65 | **39.97** | 26.22 |
| MART | 42.94 | 29.85 | 34.20 | 46.37 | 29.18 | 26.91 | 46.43 | 38.31 | 45.03 |
| TRADES | **54.26** | 22.31 | 32.64 | *63.58* | 22.66 | 32.54 | *63.08* | 37.55 | **55.43** |
| AVmixup | 51.34 | *30.64* | **36.35** | 60.10 | 33.03 | **44.82** | 55.87 | 34.89 | 42.63 |
| ARM-FAT | *51.91* | 28.28 | *34.99* | **64.27** | *35.43* | *43.29* | **63.89** | *39.07* | *51.63* |

*TABLE 8. The averages of clean and robust accuracy values obtained over all rounds on the CIFAR-10 dataset using different architectures (%)*

| | Small CNN | | | Large CNN | | | VGG-8 | | |
|---|---|---|---|---|---|---|---|---|---|
| Method | Clean | PGD | CW | Clean | PGD | CW | Clean | PGD | CW |
| PGD-AT | 26.95 | **29.34** | 16.30 | 26.61 | **34.78** | 17.32 | 29.17 | **33.05** | 24.24 |
| MART | 38.23 | 25.92 | 27.80 | 38.83 | 25.35 | 22.89 | 36.28 | 31.34 | 34.75 |
| TRADES | **49.23** | 17.30 | 22.80 | **57.27** | 18.59 | 24.82 | **48.76** | 30.57 | **39.99** |
| AVmixup | 45.13 | *26.83* | **29.49** | 49.13 | 28.87 | 34.21 | 41.46 | 28.95 | 31.26 |
| ARM-FAT | *45.67* | 26.18 | *28.42* | *56.57* | *31.51* | **35.99** | *48.56* | *32.20* | *37.04* |

*TABLE 9. The averages of the results obtained in Table 7 and Table 8 (%)*

| | Small CNN | | Large CNN | | VGG-8 | |
|---|---|---|---|---|---|---|
| Method | Average of 50th Rounds | Mean of Means | Average of 50th Rounds | Mean of Means | Average of 50th Rounds | Mean of Means |
| PGD-AT | 25.75 | 24.20 | 28.31 | 26.24 | 32.61 | 28.82 |
| MART | 35.66 | 30.65 | 34.15 | 29.02 | 43.26 | 34.12 |
| TRADES | 36.40 | 29.78 | 39.59 | 33.56 | **52.02** | **39.77** |
| AVmixup | **39.44** | **33.82** | *45.98* | *37.40* | 44.46 | 33.89 |
| ARM-FAT | *38.39* | *33.42* | **47.66** | **41.36** | *51.53* | *39.27* |

## 6.4. Evaluation Under Varying Client Numbers

To further assess the scalability and consistency of the proposed ARM-FAT framework across varying network sizes, additional experiments were conducted on the Fashion-MNIST dataset under an IID setting. The total client pool was restricted to 50 and 20 clients, with a 10% participation rate per round (i.e., 5 and 2 active clients per round, respectively). The standard FedAvg algorithm was employed for server-side aggregation. Tables 10, 11, and 12 systematically present the final round performances, the training stability across all rounds, and the overall mean accuracies for these constrained network scenarios.

The empirical results clearly demonstrate that the defense capability of ARM-FAT remains highly stable despite the drastic reduction in the number of participating clients. In both the 20-client and 50-client configurations, ARM-FAT consistently exhibits superior robustness against CW, BIM, and AA attacks. Furthermore, it achieves highly competitive accuracies on clean data, ranking as the best or second-best method across both tables. Against PGD and FGSM perturbations, ARM-FAT closely trails the specialized PGD-AT baseline, maintaining a strong and balanced defense profile.

When evaluating the holistic performance summarized in Table 12, the superiority of the proposed framework becomes even more evident. Regardless of whether the network consists of 20 or 50 clients, ARM-FAT secures the highest overall average accuracy across all data types and attack vectors. Compared to the baseline results obtained with 100 clients (Section 6.1), this sustained success confirms that ARM-FAT provides a highly scalable and reliable defense mechanism, resilient to fluctuations in client participation levels.

*TABLE 10. Clean and robust accuracy values obtained at the 50th round on the Fashion-MNIST dataset using different numbers of clients (%)*

| | 20 | | | | | | 50 | | | | | |
|---|---|---|---|---|---|---|---|---|---|---|---|---|
| Method | Clean | PGD | FGSM | CW | BIM | AA | Clean | PGD | FGSM | CW | BIM | AA |
| PGD-AT | 46.32 | **75.39** | **82.15** | 39.94 | 43.22 | 39.49 | 36.43 | **75.29** | **81.07** | 31.33 | 33.87 | 31.17 |
| MART | 83.75 | 66.59 | 74.64 | 62.86 | 79.41 | 63.43 | 83.55 | 68.57 | 75 | 64.90 | 79.88 | 66.07 |
| TRADES | 88.15 | 61.18 | 72.66 | 65.54 | 80.69 | 58.47 | *88.12* | 63.74 | 73.52 | *69.60* | 81.50 | 62.26 |
| AVmixup | *88.20* | 72.10 | 79.39 | *69.97* | *83.12* | *70.07* | 87.16 | 71.25 | 78.24 | 69.54 | *82.01* | *69.51* |
| ARM-FAT | **88.75** | *72.71* | *79.83* | **71.80** | **83.24** | **71.09** | **88.25** | *71.92* | *79.02* | **70.61** | **83.36** | **70.45** |

*TABLE 11. The averages of clean and robust accuracy values obtained over all rounds on the Fashion-MNIST dataset using different numbers of clients (%)*

| | 20 | | | | | | 50 | | | | | |
|---|---|---|---|---|---|---|---|---|---|---|---|---|
| Method | Clean | PGD | FGSM | CW | BIM | AA | Clean | PGD | FGSM | CW | BIM | AA |
| PGD-AT | 49.92 | **72.55** | **78.57** | 41.57 | 46.67 | 42.50 | 35.49 | **71.30** | **77.24** | 29.28 | 32.66 | 29.93 |
| MART | 81.38 | 65.20 | 71.82 | 60.12 | 76.96 | 61.71 | 79.99 | 64.32 | 70.04 | 60.13 | 75.88 | 61.24 |
| TRADES | *85.37* | 58.38 | 68.84 | 56.37 | 78.81 | 55.92 | **85.18** | 58.99 | 67.96 | 58.03 | *78.67* | 57.06 |
| AVmixup | 84.88 | 68.54 | 75.34 | *62.69* | *79.91* | *66.43* | 83.42 | 67.09 | 73.92 | *60.94* | 77.91 | *64.94* |
| ARM-FAT | **85.81** | *69.96* | *76.50* | **65.58** | **80.74** | **68.31** | *84.90* | *68.48* | *75.34* | **63.38** | **79.99** | **66.86** |

*TABLE 12. The averages of the results obtained in Table 10 and Table 11 (%)*

| | 20 | | 50 | |
|---|---|---|---|---|
| Method | Average of 50th Rounds | Mean of Means | Average of 50th Rounds | Mean of Means |
| PGD-AT | 54.42 | 55.30 | 48.19 | 45.98 |
| MART | 71.78 | 69.53 | 73 | 68.60 |
| TRADES | 71.12 | 67.28 | 73.12 | 67.65 |
| AVmixup | *77.14* | *72.97* | *76.29* | *71.37* |
| ARM-FAT | **77.90** | **74.48** | **77.27** | **73.16** |

## 6.5. Discussion

The empirical evaluations conclusively demonstrate that the proposed ARM-FAT framework successfully addresses the severe trade-off between natural accuracy and adversarial robustness that typically plagues existing defense mechanisms. While baseline methods such as PGD-AT excel against specific perturbations (e.g., PGD and FGSM) due to their specialized training objectives, they often suffer dramatic performance drops against other attack vectors, highlighting a lack of universal generalization.

In contrast, ARM-FAT establishes a highly balanced and universally applicable defense profile. Even in isolated scenarios where it does not rank first against a specific attack, it systematically tracks the top-performing specialized baseline, entirely avoiding the catastrophic failures observed in other methods. Furthermore, ARM-FAT’s consistent superiority across diverse data distributions, varied aggregation algorithms, and differing architectural complexities confirms that it is a robust, highly adaptable algorithm capable of securing federated learning systems across multiple data types and network conditions.

## 7. Conclusions

The inherently distributed and heterogeneous nature of Federated Learning (FL) introduces critical security vulnerabilities, rendering models particularly susceptible to adversarial attacks. In this study, we proposed Adaptive veRtex Mixup Federated Adversarial Training (ARM-FAT), a novel defense mechanism designed to fortify FL systems without compromising their performance on clean data. By combining a natural representation loss with an AVmixup loss term that is dynamically scaled by an adaptive cosine similarity coefficient, ARM-FAT effectively stabilizes the decision boundary and mitigates the risk of robust overfitting.

Comprehensive experimental evaluations confirm that ARM-FAT stands out as the most balanced and scalable defense framework among the state-of-the-art baselines. It systematically outperforms or remains highly competitive across a wide spectrum of adversarial threats (PGD, FGSM, CW, BIM, and AA) under both IID and challenging non-IID data distributions.

ARM-FAT presents a robust, modality-agnostic foundation for secure federated learning in real-world applications. Moreover, this framework can serve as a highly adaptable baseline for future research. Future directions will focus on extending the proposed adaptive regularization mechanism to other data modalities, such as natural language and audio processing, as well as integrating it with advanced defense strategies to counter simultaneous threats like data poisoning and backdoor attacks in federated networks.

## References

[1] Li, Y. (2022, January). Research and application of deep learning in image recognition. In 2022 IEEE 2nd international conference on power, electronics and computer applications (ICPECA) (pp. 994-999). IEEE.

[2] Otter, D. W., Medina, J. R., & Kalita, J. K. (2020). A survey of the usages of deep learning for natural language processing. IEEE transactions on neural networks and learning systems, 32(2), 604-624.

[3] Nassif, A. B., Shahin, I., Attili, I., Azzeh, M., & Shaalan, K. (2019). Speech recognition using deep neural networks: A systematic review. IEEE access, 7, 19143-19165.

[4] McMahan, B., Moore, E., Ramage, D., Hampson, S., & y Arcas, B. A. (2017, April). Communication-efficient learning of deep networks from decentralized data. In Artificial intelligence and statistics (pp. 1273-1282). PMLR.

[5] Xia, G., Chen, J., Yu, C., & Ma, J. (2023). Poisoning attacks in federated learning: A survey. IEEE Access, 11, 10708-10722.

[6] Lyu, L., Yu, H., & Yang, Q. (2020). Threats to federated learning: A survey. arXiv preprint arXiv:2003.02133.

[7] Gong, X., Chen, Y., Wang, Q., & Kong, W. (2022). Backdoor attacks and defenses in federated learning: State-of-the-art, taxonomy, and future directions. IEEE Wireless Communications, 30(2), 114-121.

[8] Chakraborty, A., Alam, M., Dey, V., Chattopadhyay, A., & Mukhopadhyay, D. (2021). A survey on adversarial attacks and defences. CAAI Transactions on Intelligence Technology, 6(1), 25-45.

[9] Bai, T., Luo, J., Zhao, J., Wen, B., & Wang, Q. (2021). Recent advances in adversarial training for adversarial robustness. arXiv preprint arXiv:2102.01356.

[10] Zizzo, G., Rawat, A., Sinn, M., & Buesser, B. (2020). Fat: Federated adversarial training. arXiv preprint arXiv:2012.01791.

[11] Çelik, E., & Güllü, M. K. (2025, June). Enhanced Training with Adaptive Vertex Mixup Against Adversarial Attacks in Federated Learning. In 2025 33rd Signal Processing and Communications Applications Conference (SIU) (pp. 1-4). IEEE.

[12] Li, T., Sahu, A. K., Zaheer, M., Sanjabi, M., Talwalkar, A., & Smith, V. (2020). Federated optimization in heterogeneous networks. Proceedings of Machine learning and systems, 2, 429-450.

[13] Karimireddy, S. P., Kale, S., Mohri, M., Reddi, S., Stich, S., & Suresh, A. T. (2020, November). Scaffold: Stochastic controlled averaging for federated learning. In International conference on machine learning (pp. 5132-5143). PMLR.

[14] Li, T., Sanjabi, M., Beirami, A., & Smith, V. (2019). Fair resource allocation in federated learning. arXiv preprint arXiv:1905.10497.

[15] Reddi, S., Charles, Z., Zaheer, M., Garrett, Z., Rush, K., Konečný, J., ... & McMahan, H. B. (2020). Adaptive federated optimization. arXiv preprint arXiv:2003.00295.

[16] Darzi, E., Sijtsema, N. M., & van Ooijen, P. M. A. (2024). A comparative study of federated learning methods for COVID-19 detection. Scientific Reports, 14(1), 3944.

[17] Zhou, L., Wang, M., & Zhou, N. (2024). Distributed federated learning-based deep learning model for privacy mri brain tumor detection. arXiv preprint arXiv:2404.10026.

[18] Alreshidi, F. S., Alsaffar, M., Chengoden, R., & Alshammari, N. K. (2024). Fed-CL-an atrial fibrillation prediction system using ECG signals employing federated learning mechanism. Scientific Reports, 14(1), 21038.

[19] Heidari, A., Javaheri, D., Toumaj, S., Navimipour, N. J., Rezaei, M., & Unal, M. (2023). A new lung cancer detection method based on the chest CT images using Federated Learning and blockchain systems. Artificial Intelligence in Medicine, 141, 102572.

[20] Khan, L. U., Saad, W., Han, Z., Hossain, E., & Hong, C. S. (2021). Federated learning for internet of things: Recent advances, taxonomy, and open challenges. IEEE Communications Surveys & Tutorials, 23(3), 1759-1799.

[21] Issa, W., Moustafa, N., Turnbull, B., Sohrabi, N., & Tari, Z. (2023). Blockchain-based federated learning for securing internet of things: A comprehensive survey. ACM Computing Surveys, 55(9), 1-43.

[22] Wang, R., Lai, J., Li, X., He, D., & Khan, M. K. (2024). RPIFL: Reliable and Privacy-Preserving Federated Learning for the Internet of Things. Journal of Network and Computer Applications, 221, 103768.

[23] Wang, Z., Xiao, J., Wang, L., & Yao, J. (2024). A novel federated learning approach with knowledge transfer for credit scoring. Decision Support Systems, 177, 114084.

[24] Zhang, H., Hong, J., Dong, F., Drew, S., Xue, L., & Zhou, J. (2023). A privacy-preserving hybrid federated learning framework for financial crime detection. arXiv preprint arXiv:2302.03654.

[25] Niknam, S., Dhillon, H. S., & Reed, J. H. (2020). Federated learning for wireless communications: Motivation, opportunities, and challenges. IEEE Communications Magazine, 58(6), 46-51.

[26] Liu, Y., Yuan, X., Xiong, Z., Kang, J., Wang, X., & Niyato, D. (2020). Federated learning for 6G communications: Challenges, methods, and future directions. China Communications, 17(9), 105-118.

[27] Yazdinejad, A., Dehghantanha, A., Karimipour, H., Srivastava, G., & Parizi, R. M. (2024). A robust privacy-preserving federated learning model against model poisoning attacks. IEEE Transactions on Information Forensics and Security.

[28] Yan, G., Wang, H., Yuan, X., & Li, J. (2023, June). Defl: Defending against model poisoning attacks in federated learning via critical learning periods awareness. In Proceedings of the AAAI Conference on Artificial Intelligence (Vol. 37, No. 9, pp. 10711-10719).

[29] Tolpegin, V., Truex, S., Gursoy, M. E., & Liu, L. (2020). Data poisoning attacks against federated learning systems. In Computer security–ESORICs 2020: 25th European symposium on research in computer security, ESORICs 2020, guildford, UK, September 14–18, 2020, proceedings, part i 25 (pp. 480-501). Springer International Publishing.

[30] Doku, R., & Rawat, D. B. (2021, January). Mitigating data poisoning attacks on a federated learning-edge computing network. In 2021 IEEE 18th Annual Consumer Communications & Networking Conference (CCNC) (pp. 1-6). IEEE.

[31] Liu, G., Tian, Z., Chen, J., Wang, C., & Liu, J. (2023). TEAR: Exploring temporal evolution of adversarial robustness for membership inference attacks against federated learning. IEEE Transactions on Information Forensics and Security.

[32] Fan, K., Hong, J., Li, W., Zhao, X., Li, H., & Yang, Y. (2023). Flsg: a novel defense strategy against inference attacks in vertical federated learning. IEEE Internet of Things Journal.

[33] Xie, C., Chen, M., Chen, P. Y., & Li, B. (2021, July). Crfl: Certifiably robust federated learning against backdoor attacks. In International Conference on Machine Learning (pp. 11372-11382). PMLR.

[34] Goodfellow, I. J., Shlens, J., & Szegedy, C. (2014). Explaining and harnessing adversarial examples. arXiv preprint arXiv:1412.6572.

[35] Madry, A. (2017). Towards deep learning models resistant to adversarial attacks. arXiv preprint arXiv:1706.06083.

[36] Carlini, N., & Wagner, D. (2017, May). Towards evaluating the robustness of neural networks. In 2017 ieee symposium on security and privacy (sp) (pp. 39-57). Ieee.

[37] Croce, F., & Hein, M. (2020, November). Reliable evaluation of adversarial robustness with an ensemble of diverse parameter-free attacks. In International conference on machine learning (pp. 2206-2216). PMLR.

[38] Kurakin, A., Goodfellow, I. J., & Bengio, S. (2018). Adversarial examples in the physical world. In Artificial intelligence safety and security (pp. 99-112). Chapman and Hall/CRC.

[39] Dong, Y., Liao, F., Pang, T., Su, H., Zhu, J., Hu, X., & Li, J. (2018). Boosting adversarial attacks with momentum. In Proceedings of the IEEE conference on computer vision and pattern recognition (pp. 9185-9193).

[40] Zhang, H., Yu, Y., Jiao, J., Xing, E., El Ghaoui, L., & Jordan, M. (2019, May). Theoretically principled trade-off between robustness and accuracy. In International conference on machine learning (pp. 7472-7482). PMLR.

[41] Lee, S., Lee, H., & Yoon, S. (2020). Adversarial vertex mixup: Toward better adversarially robust generalization. In Proceedings of the IEEE/CVF Conference on Computer Vision and Pattern Recognition (pp. 272-281).

[42] Wang, Y., Zou, D., Yi, J., Bailey, J., Ma, X., & Gu, Q. (2019, September). Improving adversarial robustness requires revisiting misclassified examples. In International conference on learning representations.

[43] Kannan, H., Kurakin, A., & Goodfellow, I. (2018). Adversarial logit pairing. arXiv preprint arXiv:1803.06373.

[44] Shah, D., Dube, P., Chakraborty, S., & Verma, A. (2021). Adversarial training in communication constrained federated learning. arXiv preprint arXiv:2103.01319.

[45] Hong, J., Wang, H., Wang, Z., & Zhou, J. (2023, June). Federated robustness propagation: sharing adversarial robustness in heterogeneous federated learning. In Proceedings of the AAAI Conference on Artificial Intelligence (Vol. 37, No. 7, pp. 7893-7901).

[46] Zhang, J., Li, B., Chen, C., Lyu, L., Wu, S., Ding, S., & Wu, C. (2023, June). Delving into the adversarial robustness of federated learning. In Proceedings of the AAAI conference on artificial intelligence (Vol. 37, No. 9, pp. 11245-11253).

[47] Chen, C., Liu, Y., Ma, X., & Lyu, L. (2022). Calfat: Calibrated federated adversarial training with label skewness. Advances in Neural Information Processing Systems, 35, 3569-3581.

[48] Lee, S. (2024). Adaptive Selection of Loss Function for Federated Learning Clients under Adversarial Attacks. IEEE Access.

[49] Catak, F. O., & Kuzlu, M. (2024, June). A Federated Adversarial Learning Approach for Robust Spectrum Sensing. In 2024 13th Mediterranean Conference on Embedded Computing (MECO) (pp. 1-4). IEEE.

[50] Bondok, A. H., Mahmoud, M., Badr, M. M., Fouda, M. M., & Alsabaan, M. (2024, January). A Distillation-Based Attack Against Adversarial Training Defense for Smart Grid Federated Learning. In 2024 IEEE 21st Consumer Communications & Networking Conference (CCNC) (pp. 963-968). IEEE.

[51] Bondok, A. H., Mahmoud, M., Badr, M. M., Fouda, M. M., Abdallah, M., & Alsabaan, M. (2023). Novel evasion attacks against adversarial training defense for smart grid federated learning. IEEE Access.

[52] Hallaji, E., Razavi-Far, R., Saif, M., & Herrera-Viedma, E. (2023). Label noise analysis meets adversarial training: A defense against label poisoning in federated learning. Knowledge-Based Systems, 266, 110384.

[53] Luo, S., Zhu, D., Li, Z., & Wu, C. (2021). Ensemble federated adversarial training with non-iid data. arXiv preprint arXiv:2110.14814.

[54] Zhang, Y., Liu, J., Guan, Z., Zhao, B., Leng, X., & Bian, S. (2023). ARMOR: Differential Model Distribution for Adversarially Robust Federated Learning. Electronics, 12(4), 842.

[55] Qiao, Y., Adhikary, A., Zhang, C., & Hong, C. S. (2024). Towards Robust Federated Learning via Logits Calibration on Non-IID Data. arXiv preprint arXiv:2403.02803.

[56] Qiao, Y., Adhikary, A., Kim, K. T., Zhang, C., & Hong, C. S. (2024, June). Knowledge distillation assisted robust federated learning: Towards edge intelligence. In ICC 2024-IEEE International Conference on Communications (pp. 843-848). IEEE.

[57] Çelik, E., & Güllü, M. K. (2025). Mitigating Adversarial Attacks on ECG Classification in Federated Learning via Adversarial Training. Artificial Intelligence Theory and Applications, 5(1), 18-28. https://izlik.org/JA74PE68YY

[58] Y. LeCun, “The mnist database of handwritten digits,” http://yann.lecun.com/exdb/mnist/, 1998.

[59] Xiao, H., Rasul, K., & Vollgraf, R. (2017). Fashion-mnist: a novel image dataset for benchmarking machine learning algorithms. arXiv preprint arXiv:1708.07747.

[60] Krizhevsky, A., & Hinton, G. (2009). Learning multiple layers of features from tiny images.

[61] Simonyan, K., & Zisserman, A. (2014). Very deep convolutional networks for large-scale image recognition. arXiv preprint arXiv:1409.1556.

[62] Beutel, D. J., Topal, T., Mathur, A., Qiu, X., Fernandez-Marques, J., Gao, Y., ... & Lane, N. D. (2020). Flower: A friendly federated learning research framework. arXiv preprint arXiv:2007.14390.

[63] Paszke, A., Gross, S., Massa, F., Lerer, A., Bradbury, J., Chanan, G., ... & Chintala, S. (2019). Pytorch: An imperative style, high-performance deep learning library. Advances in neural information processing systems, 32.

[64] Kim, H. (2020). Torchattacks: A pytorch repository for adversarial attacks. arXiv preprint arXiv:2010.01950.